\ifdefined\XeTeXversion
  \RequirePackage[OT1]{fontenc}
\fi
\documentclass[conference]{IEEEtran}
\IEEEoverridecommandlockouts

\usepackage{cite}
\usepackage{jabbrv}
\usepackage{amsmath,amssymb,amsfonts}
\usepackage{graphicx}
\usepackage{textcomp}
\usepackage{xcolor}
\def\BibTeX{{\rm B\kern-.05em{\sc i\kern-.025em b}\kern-.08em
    T\kern-.1667em\lower.7ex\hbox{E}\kern-.125emX}}

\usepackage{booktabs,multirow}
\usepackage[ruled,vlined,linesnumbered]{algorithm2e}
\begin{document}
\bstctlcite{IEEEcontrol}

\title{DualLog: Dual View Log Envelope Features\\for Multimodal EEG--EMG Classification
\thanks{This work was partly supported by the Institute of Information \& Communications Technology Planning \& Evaluation (IITP) grant funded by the Korea government (MSIT) (No. RS-2019-II190079, Artificial Intelligence Graduate School Program (Korea University)) and the National Research Foundation of Korea (NRF) grant funded by the Korea government (MSIT) (No. RS-2026-25608054, Development of Agentic Brain-To-Speech Technology Based on a Neural Foundation Model).}}

\author{\IEEEauthorblockN{Jun-Young Kim}
\IEEEauthorblockA{\textit{Dept. of Artificial Intelligence}\\
\textit{Korea University}\\
Seoul, Republic of Korea \\
j\_y\_kim@korea.ac.kr}
\and
\IEEEauthorblockN{Ji-Hoon Heo}
\IEEEauthorblockA{\textit{Dept. of Artificial Intelligence}\\
\textit{Korea University}\\
Seoul, Republic of Korea \\
jihoon\_heo@korea.ac.kr}
\and
\IEEEauthorblockN{Byung-Kwan Ko}
\IEEEauthorblockA{\textit{Dept. of Artificial Intelligence} \\
\textit{Korea University}\\
Seoul, Republic of Korea \\
leaderbk525@korea.ac.kr} \\
}

\maketitle

\begin{abstract}
Electroencephalogram (EEG) and electromyogram (EMG) recordings capture different aspects of motor activity during handwriting. Their combined use requires preprocessing that preserves informative patterns from both signals. In addition to spatial and spectral relationships, changes in activity strength over time may provide complementary information for character recognition. We therefore propose DualLog, which describes these changes in amplitude over time through two views based on elapsed time and activity progression. We collected synchronized EEG and EMG recordings from 21 participants performing self paced handwriting of 26 letters. We evaluated recognition using EEG alone and combined EEG--EMG inputs under a common participant specific classification protocol, comparing a pair envelope bank, adapted multivariate power frequency (MPF) features, DualLog, and MPF+DualLog. DualLog gives the highest mean accuracy using EEG alone, while its EEG--EMG performance is close to MPF. Combining MPF and DualLog features within each modality achieves the highest EEG--EMG mean accuracy of 69.93~\%. These results support combining temporal, amplitude, spatial, and spectral information for multimodal handwriting recognition.
\end{abstract}

\begin{IEEEkeywords}
brain-computer interface, electroencephalogram, deep learning, multimodal classification, feature extraction
\end{IEEEkeywords}

\section{INTRODUCTION}
Brain-computer interfaces use brain activity to support communication and control~\cite{jeong2022competition,lee2021decoding}. Electroencephalogram (EEG) recordings measure electrical activity at the scalp. During motor tasks, EEG can be combined with electromyogram (EMG) recordings of muscle activity~\cite{leeb2011}. These signals offer different views of the same task. Differences in signal scale and structure make the choice of preprocessing important. This study examines how to extract useful features from both for handwritten character recognition.

A feature representation determines which signal patterns reach the classifier. EEG classification uses spatial and temporal patterns, including relationships between channels~\cite{ahn2023multiscale,lee2023voicereconstruction,barachant2012}. Brain network features describe spatial patterns and how they vary over time~\cite{yu2019weighted,zhao2020diagnosis}. Movement recognition uses EMG or video features~\cite{kaifosh2025,lee2006gesture}. Multiscale features can capture spectral detail in EEG and audio~\cite{ahn2023multiscale,kim2021fregan}. We therefore compare the same preprocessing methods on EEG and EMG.

Multivariate power frequency (MPF) features were used in a surface EMG neuromotor interface~\cite{kaifosh2025}. Our adaptation describes relationships among channels within frequency bands over successive short windows. It retains time information while emphasizing spatial and spectral structure. Normalization emphasizes relative channel patterns over overall signal strength. A representation that directly tracks changes in signal strength could provide additional information for character recognition.

Repeated movements can vary in timing, motivating temporal alignment methods~\cite{cuturi2017}. We propose DualLog to describe how activity strength changes over time. It extracts an envelope, a smooth measure of signal strength, within each frequency band. A physical time view samples the envelopes at regular times. An activity progress view places more samples where the envelopes change rapidly. Logarithmic compression reduces the amplitude range of both views. Together, they describe activity according to elapsed time and its progression within a trial. These feature operations are specified in advance and use no class labels.

Different representations can capture complementary aspects of the same signal. This principle has been explored in speech synthesis through the integration of linguistic and acoustic features~\cite{lee2022hierspeech,lee2025hierspeechpp}. Related approaches have also been applied to voice conversion~\cite{qian2020,choi2023diffhiervc,choi2024dddmvc}. In our study, MPF emphasizes spatial and spectral relationships, while DualLog captures temporal amplitude dynamics. We investigate whether combining these features improves recognition with EEG alone or with EEG and EMG.


\begingroup
\small
\DontPrintSemicolon
\SetAlgoVlined
\SetAlgoNoEnd
\SetAlFnt{\small}
\SetAlCapFnt{\small\bfseries}
\SetAlCapNameFnt{\small\bfseries}
\SetAlgoNlRelativeSize{-1}
\setlength{\algomargin}{1.0em}
\SetInd{0.35em}{0.65em}
\SetKwInput{KwIn}{Input}
\SetKwInput{KwOut}{Output}
\SetKwComment{Comment}{$\triangleright$\ }{}
\SetCommentSty{textit}
\begin{algorithm}[!t]
\caption{MPF, DualLog, and MPF+DualLog features}
\label{alg:features}
\KwIn{Trials $U_i,V_i$, training set $\mathcal T$, and
operators from Algorithm~2, for one modality.}
\KwOut{$z_i^{\mathrm M}$ (MPF), $z_i^{\mathrm D}$ (DualLog),
$z_i^{\mathrm{MD}}$ (MPF+DualLog).}
\Comment*[l]{MPF: fast Fourier transform (FFT), then matrix log}
\ForEach{window $\ell$ and MPF band $b$}{
  $A_{i\ell b}\gets\left|\operatorname{FFT}
      (w\odot U_{i\ell})\right|_{f\in\mathcal B_b^{\mathrm M}}$\;
  $G\gets A_{i\ell b}A_{i\ell b}^{\top}$\;
  $\widetilde G\gets G/\operatorname{tr}(G)$ (zero if $G=0$)\;
  $L\gets\log_{\mathrm{mat}}(\widetilde G+10^{-6}I_C)$\;
  $P_i[\ell,b,k,c]\gets L_{c,(c+k)\bmod C}$\;
  \Comment*[l]{$k=0,\ldots,3$; $c=0,\ldots,C-1$}
}
\Comment*[l]{DualLog: moving average (MA) envelopes}
$r_{ic}(t)\gets\sqrt{\operatorname{MA}[V_{ic}^{2}](t)}$\;
$a_i(t)\gets\|r_i(t)-r_i(t-\Delta t)\|_2$\;
$s_i(t)\gets\displaystyle\frac{\sum_{t_L<t'\le t}a_i(t')}
                              {\sum_{t_L<t'\le t_R}a_i(t')}$\;
$u_j\gets(j+\tfrac12)/32$,\quad $j=0,\ldots,31$\;
$t_{ij}^{\mathrm t}\gets t_L+u_j(t_R-t_L)$;
\quad $t_{ij}^{\mathrm p}\gets s_i^{-1}(u_j)$\;
\Comment*[l]{Uniform time (t) vs. uniform progress (p)}
\ForEach{bandpass (BP) filter $b$ and channel $c$}{
  $R_{ibc}(t)\gets\sqrt{\operatorname{MA}
                  [\operatorname{BP}_b(V_{ic})^2](t)}$\;
  $D_i[v,j,b,c]\gets R_{ibc}(t_{ij}^{v})$,\quad $v\in\{\mathrm t,\mathrm p\}$\;
  \Comment*[l]{Sample both grids by linear interpolation}
  $q_{bc}\gets\max\!\left\{\operatorname*{median}_{i\in\mathcal T}
               \frac1{32}\sum_j D_i[\mathrm t,j,b,c],10^{-12}\right\}$\;
  $D_i[v,j,b,c]\gets\log(1+D_i[v,j,b,c]/q_{bc})$\;
}
\Comment*[l]{Apply $\mathcal Z_{\mathcal T}$ from Algorithm 2; concatenate}
$z_i^{\mathrm M}\gets\operatorname{vec}(\mathcal Z_{\mathcal T}^{P}(P_i))$;
\quad $z_i^{\mathrm D}\gets\operatorname{vec}(\mathcal Z_{\mathcal T}^{D}(D_i))$\;
$z_i^{\mathrm{MD}}\gets[z_i^{\mathrm M};z_i^{\mathrm D}]$\;
\end{algorithm}
\endgroup


\begingroup
\small
\DontPrintSemicolon
\SetAlgoVlined
\SetAlgoNoEnd
\SetAlFnt{\small}
\SetAlCapFnt{\small\bfseries}
\SetAlCapNameFnt{\small\bfseries}
\SetAlgoNlRelativeSize{-1}
\setlength{\algomargin}{1.0em}
\SetInd{0.35em}{0.65em}
\SetKwInput{KwIn}{Input}
\SetKwInput{KwOut}{Output}
\SetKwComment{Comment}{$\triangleright$\ }{}
\SetCommentSty{textit}
\begin{algorithm}[!t]
\caption{Preprocessing and settings}
\label{alg:preprocessing}
\KwIn{Native recordings $S^{(m)}$ at 2~kHz with $C=32$
(EEG) or $8$ (EMG); valid first button release anchors $\tau_i$.}
\KwOut{Epochs $U_i$ (MPF), $V_i$ (DualLog);
training set $\mathcal T$ and normalizer $\mathcal Z_{\mathcal T}$.}
\Comment*[l]{Shared epochs and splits (offline, per subject)}
Define $\mathcal E_i$: 2,601 samples ($0$--$1.3$~s),
starting at the sample nearest $\tau_i$\;
Split trials chronologically $80/10/10$ (training/validation/test);
purge earlier trials overlapping a later partition\;
\ForEach{modality $m$ independently}{
  $X_i\gets\mathcal E_i(S^{(m)})$\;
  \Comment*[l]{MPF input: baseline removal only}
  $U_{ic}(n)\gets X_{ic}(n)-\frac1{201}\sum_{h=0}^{200}X_{ic}(h)$\;
  \Comment*[l]{DualLog: zero phase finite impulse response notch}
  \ForEach{partition $p\in\{\mathrm{train},\mathrm{val},\mathrm{test}\}$}{
    $H^p\gets\operatorname{Notch}_{60,120,180,240\,\mathrm{Hz}}
             (S^{(m),p})$\;
    $H_c^p(t)\gets H_c^p(t)-\frac1C\sum_{c'=0}^{C-1}H_{c'}^p(t)$\;
    $Y_i\gets\mathcal E_i(H^p)$ for $i$ in partition $p$\;
    $V_{ic}(n)\gets Y_{ic}(n)-\frac1{2601}\sum_{h=0}^{2600}Y_{ic}(h)$\;
  }
}
\Comment*[l]{Operators used in Algorithm 1}
MPF: 160 sample Hann $w$; hop 40; 256 point FFT.\newline
$\mathcal B_b^{\mathrm M}$ edges (Hz): $0,62.5,125,250,375,625,1000$\;
DualLog $\operatorname{BP}_b$: 4th order Butterworth,
zero phase per trial; band edges (Hz):
$20,60,100,150,250,350,450$\;
$\operatorname{MA}$: centered 100 sample mean, reflected edges;
$\Delta t=0.5$~ms\;
$[t_L,t_R]=[0.1255,1.1745]$~s;
$s_i^{-1}$: linearly interpolated generalized inverse.
Use $t^{\mathrm p}=t^{\mathrm t}$ if total variation $\le10^{-12}$\;
\Comment*[l]{Training data standardization}
\ForEach{modality $m$, $F\in\{P,D\}$, and channel $g$}{
  $\mu_g\gets\operatorname{mean}_{i\in\mathcal T,j}F_i[j,g]$\;
  $\sigma_g\gets\max(\operatorname{std}_{i\in\mathcal T,j}F_i[j,g],10^{-8})$\;
  $\mathcal Z_{\mathcal T}^{F}(F_i)[j,g]\gets(F_i[j,g]-\mu_g)/\sigma_g$\;
}
Reuse training $q$ (Algorithm~1), $\mu$, $\sigma$ on val/test\;
\let\nl\relax
\begin{minipage}{\hsize}
\footnotesize\raggedright
$j$: frame; $g$: band/ring/channel ($P$),\\
or view/band/channel ($D$).
\end{minipage}
\end{algorithm}
\endgroup

We compare the pair envelope bank, MPF, DualLog, and MPF+DualLog for 26 letter recognition in 21 participants. MPF+DualLog joins both feature blocks within each modality. All methods use the same convolutional neural network (CNN) architecture. Separate EEG and EMG models are trained, and their class probabilities are averaged equally~\cite{kittler1998}. DualLog performs best with EEG alone but gives EEG--EMG accuracy close to MPF. MPF+DualLog achieves the highest EEG--EMG accuracy, reaching 69.93~\%.

\section{METHODS}
\subsection{Handwriting Data and Classification Task}
Twenty-one participants wrote at their own pace on a tablet using randomized Android app prompts (A--Z, 80 trials per letter). We sampled EEG (32 channels) and EMG (eight channels) at 2,000~Hz and synchronized both with tablet data via Lab Streaming Layer. Classification uses 1.3~s epochs aligned to button release, excluding blank trials. All participants provided informed consent. The Korea University Institutional Review Board approved the study (\mbox{KUIRB-2025-0547-01}).

Recorded tablet variables included $x$ and $y$ for planar stylus position, pressure for contact level, distance for stylus to screen proximity, and tilt for stylus inclination. The prompted letter is the class label, and EEG and EMG supply the classifier inputs.

Each participant's trials are split chronologically into 80~\% training, 10~\% validation, and 10~\% test sets, removing signal overlap across partitions. Training derived amplitude scales and normalization statistics are fixed for validation and testing.

\subsection{Preprocessing Representations}
Algorithms~\ref{alg:features} and~\ref{alg:preprocessing} specify the feature operators, method specific inputs, and training normalization. EEG and EMG use identical settings with separately computed statistics.

\begin{figure*}[t]
\centering
\includegraphics[width=0.95\textwidth]{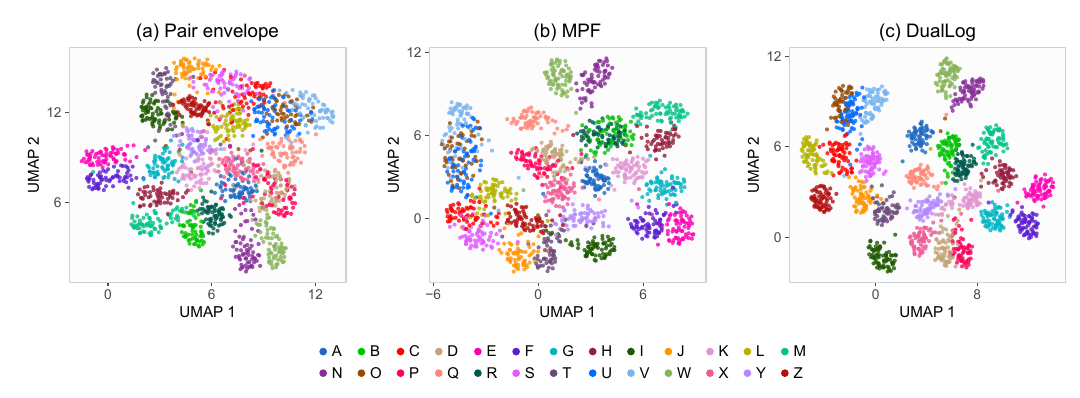}
\caption{UMAP of EMG CNN representations from the same S01 training trials: (a) pair envelope, (b) MPF, and (c) DualLog. Colors identify the 26 letters; axis limits are independent.}
\label{fig:emg_umap}
\end{figure*}

\subsubsection{Pair Envelope Bank}
Partition local zero phase notch filtering at the first four harmonics of 60~Hz and baseline removal precede differencing of successive saved channels, giving 16 EEG pairs and four EMG pairs. Mean centered, rectified signals are exponentially smoothed with time constants of 20~ms, 40~ms, and 80~ms and sampled at 32 locations over the epoch.

\subsubsection{MPF}
The local adaptation forms Gram matrices of spectral magnitudes in short windows and frequency bands~\cite{kaifosh2025}. Trace normalization emphasizes relative channel structure, and the regularized matrix logarithm maps it to feature coordinates. The diagonal and three cyclic off diagonal rings summarize spectral relationships.

\subsubsection{DualLog}
Following common average referencing, bandwise root mean square envelopes are sampled on physical time and activity progress grids. Progress is the normalized cumulative change of the broadband envelope vector, allocating more samples to rapidly changing portions. Logarithmic compression uses training derived band/channel scales. Each modality defines its own progress grid and reference amplitudes.

\subsubsection{MPF+DualLog}
Separately standardized MPF and DualLog features are concatenated within each modality.

\subsection{Classification and Multimodal Prediction}
The shared feature coordinate CNN contains three convolutional blocks with channels $(16,32,64)$, kernels $(7,5,3)$, and strides $(2,2,1)$. Each block uses batch normalization and rectified linear unit (ReLU) activations, with max pooling in the first two. Adaptive average pooling to 40 positions precedes a 128 unit layer, ReLU, dropout of 0.2, and a 26 class output.

Models use cross entropy loss and adaptive moment estimation with decoupled weight decay~\cite{loshchilov2019}. For each participant, method, and modality, training uses batch size 64, weight decay $10^{-4}$, and seed 42. Training uses 60 epochs with a single decreasing cosine half cycle from $10^{-3}$ to $10^{-5}$~\cite{loshchilov2017}. We select the checkpoint by highest validation balanced accuracy, breaking ties by validation loss.

EEG and EMG class probabilities for method $r$ are averaged with equal weights:
\begin{equation}
 p_r(y\mid x)=\tfrac12 p_r^{\mathrm{EEG}}(y\mid x^{\mathrm{EEG}})
             +\tfrac12 p_r^{\mathrm{EMG}}(y\mid x^{\mathrm{EMG}}).
 \label{eq:fusion}
\end{equation}
Late fusion selects the most probable class~\cite{kittler1998}. We report test accuracy (AVG and SD). For MPF+DualLog, we assess the contribution of EEG using an exploratory two-sided paired permutation test on participant-level accuracy differences.

For qualitative analysis, we apply uniform manifold approximation and projection (UMAP) to the 128 dimensional activations of the trained EMG CNNs from the same S01 training trials~\cite{healy2024uniform}. Principal component analysis first reduces the activations to 50 components. UMAP uses 50 neighbors, a minimum distance of 0.8, and seed 42. Both projection steps use no class labels.

\section{RESULTS AND DISCUSSION}
\subsection{EEG--EMG Classification}
\begin{table}[t]
\centering
\caption{EEG--EMG classification accuracy (\%) for each participant across four preprocessing methods.}
\label{tab:eeg_emg_accuracy}
\small
\setlength{\tabcolsep}{3pt}
\renewcommand{\arraystretch}{1.05}
\begin{tabular*}{\columnwidth}{@{\extracolsep{\fill}}c *{4}{c}}
\toprule
\multirow{2}{*}{Subject} & \multicolumn{4}{c}{EEG + EMG (1:1 probability ensemble)} \\
\cmidrule(lr){2-5}
 & \parbox[c]{0.17\columnwidth}{\centering Pair env.}
 & \parbox[c]{0.17\columnwidth}{\centering MPF}
 & \parbox[c]{0.17\columnwidth}{\centering DualLog}
 & \parbox[c]{0.17\columnwidth}{\centering MPF +\\DualLog} \\
\midrule
S01 & 60.98 & 69.27 & 75.12 & \textbf{78.54} \\
S02 & 82.27 & 87.68 & 79.31 & \textbf{88.18} \\
S03 & 46.63 & 63.94 & 61.06 & \textbf{65.87} \\
S04 & 71.43 & 74.88 & \textbf{87.68} & 84.73 \\
S05 & 39.70 & 56.78 & 52.76 & \textbf{60.80} \\
S06 & 48.04 & 72.06 & 68.14 & \textbf{75.49} \\
S07 & 71.14 & 61.19 & \textbf{81.59} & 80.60 \\
S08 & 54.23 & 58.71 & 61.69 & \textbf{62.69} \\
S09 & 70.50 & 81.00 & \textbf{83.50} & 82.50 \\
S10 & 61.08 & 77.34 & 62.07 & \textbf{78.33} \\
S11 & 55.67 & \textbf{65.52} & 47.29 & 65.02 \\
S12 & 24.14 & 31.03 & 37.93 & \textbf{38.42} \\
S13 & 17.24 & 41.87 & 50.25 & \textbf{53.20} \\
S14 & 44.33 & 64.53 & 57.64 & \textbf{70.44} \\
S15 & 18.05 & \textbf{53.17} & 52.20 & 49.27 \\
S16 & 61.81 & 64.82 & 70.85 & \textbf{72.36} \\
S17 & 46.31 & 70.44 & 64.53 & \textbf{78.33} \\
S18 & 57.21 & \textbf{78.61} & 72.14 & 77.61 \\
S19 & 37.56 & 56.10 & \textbf{65.37} & 62.93 \\
S20 & 54.46 & 57.43 & 56.44 & \textbf{62.87} \\
S21 & 67.16 & 77.94 & 74.51 & \textbf{80.39} \\
\midrule
AVG & 51.90 & 64.97 & 64.86 & \textbf{69.93} \\
SD & 17.57 & 13.34 & 12.97 & 12.69 \\
\bottomrule
\end{tabular*}
\par\smallskip
\begin{minipage}{\columnwidth}\footnotesize
AVG, average accuracy across participants; SD, sample standard deviation; bold, highest accuracy per row. Pair env., pair envelope bank.
\end{minipage}
\end{table}

Table~\ref{tab:eeg_emg_accuracy} reports the 21 participants. MPF+DualLog achieves \mbox{69.93~$\pm$~12.69~\%} mean accuracy, compared with \mbox{64.97~$\pm$~13.34~\%} for MPF, \mbox{64.86~$\pm$~12.97~\%} for DualLog, and \mbox{51.90~$\pm$~17.57~\%} for the pair envelope bank. Its gains are 4.96 percentage points over MPF and 5.07 points over DualLog. It exceeds MPF in 18 participants and DualLog in 16, achieving the highest accuracy among the four pipelines in 14. MPF leads in three participants and DualLog in four.

Figure~\ref{fig:emg_umap} shows more organized class groups for MPF and DualLog than for the pair envelope bank. The two representations display different patterns of separation and overlap among letters. These supervised training representations provide a qualitative view of the information retained by each pipeline.

\subsection{EEG Contribution}
Mean accuracies using EEG alone are 9.05~\%, 9.73~\%, 13.72~\%, and 11.92~\% for the pair envelope bank, MPF, DualLog, and MPF+DualLog, respectively. DualLog ranks highest for EEG alone. For MPF+DualLog, averaging increases mean accuracy from 68.72~\% with EMG alone to 69.93~\% with EEG and EMG. The mean gain of 1.22 percentage points is statistically significant across the 21 participants ($p = 0.0215$). Eight participants improve, ten remain unchanged, and three decrease. These results suggest that EEG provides a modest contribution to multimodal classification, although the benefit varies across participants.

\subsection{Interpretation and Limitations}
The gain with MPF+DualLog may reflect complementary features as well as differences in preprocessing and input size. Although we evaluated MPF and DualLog individually and in combination, the contribution of each DualLog view remains unclear. Future work should isolate each view through ablation studies and examine how the two sampling grids affect the temporal alignment of signal envelopes across repeated trials.

The ranking for EEG alone favors DualLog, whereas the multimodal ranking favors MPF+DualLog. This distinction suggests that representation selection should consider the intended use of EEG together with the companion modality. The identical 20--450~Hz DualLog bands warrant careful interpretation of high frequency scalp activity, given the potential contribution of muscle artifacts~\cite{uriguen2015}. Evaluating lower frequency EEG content and separating cortical and muscular sources would clarify the information responsible for the observed EEG benefit.

The evaluation covers participant specific classification using one session per participant and a single random seed. Neural network confidence can be miscalibrated~\cite{guo2017}. This motivates further validation of probability averaging and the stability of these representations across recording sessions.

\section{CONCLUSION}
We compared four preprocessing pipelines for participant specific 26 class EEG--EMG character classification in 21 participants using a shared CNN protocol. MPF+DualLog achieved 69.93~\% mean accuracy, improving on the local MPF adaptation by 4.96 percentage points. DualLog provided the strongest result using EEG alone, while equal probability averaging yielded a modest, participant dependent gain. The comparison supports combining spectral relationships with temporal activity summaries when selecting preprocessing for handwriting classification. Future studies should isolate amplitude compression and progress sampling and assess the stability of these representations across recording sessions.

\bibliographystyle{jabbrv_IEEEtran}
\bibliography{references}

\begin{thebibliography}{10}
\providecommand{\url}[1]{#1}
\csname url@samestyle\endcsname
\providecommand{\newblock}{\relax}
\providecommand{\bibinfo}[2]{#2}
\providecommand{\BIBentrySTDinterwordspacing}{\spaceskip=0pt\relax}
\providecommand{\BIBentryALTinterwordstretchfactor}{4}
\providecommand{\BIBentryALTinterwordspacing}{\spaceskip=\fontdimen2\font plus
\BIBentryALTinterwordstretchfactor\fontdimen3\font minus \fontdimen4\font\relax}
\providecommand{\BIBforeignlanguage}[2]{{%
\expandafter\ifx\csname l@#1\endcsname\relax
\typeout{** WARNING: IEEEtran.bst: No hyphenation pattern has been}%
\typeout{** loaded for the language `#1'. Using the pattern for}%
\typeout{** the default language instead.}%
\else
\language=\csname l@#1\endcsname
\fi
#2}}
\providecommand{\BIBdecl}{\relax}
\BIBdecl

\bibitem{jeong2022competition}
J.-H. Jeong \emph{et~al.}, ``2020 international brain--computer interface competition: {A} review,'' \emph{\JournalTitle{Front. Hum. Neurosci.}}, vol.~16, 2022, p. 898300.

\bibitem{lee2021decoding}
D.-Y. Lee, M.~Lee, and S.-W. Lee, ``Decoding imagined speech based on deep metric learning for intuitive {BCI} communication,'' \emph{\JournalTitle{IEEE Trans. Neural Syst. Rehabil. Eng.}}, vol.~29, 2021, pp. 1363--1374.

\bibitem{leeb2011}
R.~Leeb, H.~Sagha, R.~Chavarriaga, and J.~d.~R. Mill{\'a}n, ``A hybrid brain--computer interface based on the fusion of electroencephalographic and electromyographic activities,'' \emph{\JournalTitle{J. Neural Eng.}}, vol.~8, no.~2, 2011, p. 025011.

\bibitem{ahn2023multiscale}
H.-J. Ahn, D.-H. Lee, J.-H. Jeong, and S.-W. Lee, ``Multiscale convolutional transformer for {EEG} classification of mental imagery in different modalities,'' \emph{\JournalTitle{IEEE Trans. Neural Syst. Rehabil. Eng.}}, vol.~31, 2023, pp. 646--656.

\bibitem{lee2023voicereconstruction}
Y.-E. Lee, S.-H. Lee, S.-H. Kim, and S.-W. Lee, ``Towards voice reconstruction from {EEG} during imagined speech,'' in \emph{\JournalTitle{Proc. Ann. AAAI Conf. Artif. Intell.}}, 2023, pp. 6030--6038.

\bibitem{barachant2012}
A.~Barachant, S.~Bonnet, M.~Congedo, and C.~Jutten, ``Multiclass brain--computer interface classification by {Riemannian} geometry,'' \emph{\JournalTitle{IEEE Trans. Biomed. Eng.}}, vol.~59, no.~4, 2012, pp. 920--928.

\bibitem{yu2019weighted}
R.~Yu, L.~Qiao, M.~Chen, S.-W. Lee, X.~Fei, and D.~Shen, ``Weighted graph regularized sparse brain network construction for {MCI} identification,'' \emph{\JournalTitle{Pattern Recognit.}}, vol.~90, 2019, pp. 220--231.

\bibitem{zhao2020diagnosis}
F.~Zhao, Z.~Chen, I.~Rekik, S.-W. Lee, and D.~Shen, ``Diagnosis of autism spectrum disorder using central-moment features from low- and high-order dynamic resting-state functional connectivity networks,'' \emph{\JournalTitle{Front. Neurosci.}}, vol.~14, 2020, p. 258.

\bibitem{kaifosh2025}
P.~Kaifosh, T.~R. Reardon, and {CTRL-labs at Reality Labs}, ``A generic non-invasive neuromotor interface for human-computer interaction,'' \emph{\JournalTitle{Nature}}, vol. 645, no. 8081, 2025, pp. 702--711.

\bibitem{lee2006gesture}
S.-W. Lee, ``Automatic gesture recognition for intelligent human-robot interaction,'' in \emph{\JournalTitle{Proc. 7th Int. Conf. Autom. Face Gesture Recognit.}}, 2006, pp. 645--650.

\bibitem{kim2021fregan}
J.-H. Kim, S.-H. Lee, J.-H. Lee, and S.-W. Lee, ``{Fre-GAN}: Adversarial frequency-consistent audio synthesis,'' in \emph{\JournalTitle{Proc. INTERSPEECH}}, 2021, pp. 2197--2201.

\bibitem{cuturi2017}
M.~Cuturi and M.~Blondel, ``Soft-{DTW}: A differentiable loss function for time-series,'' in \emph{\JournalTitle{Proc. Int. Conf. Mach. Learn.}}, 2017, pp. 894--903.

\bibitem{lee2022hierspeech}
S.-H. Lee, S.-B. Kim, J.-H. Lee, E.~Song, M.-J. Hwang, and S.-W. Lee, ``{HierSpeech}: Bridging the gap between text and speech by hierarchical variational inference using self-supervised representations for speech synthesis,'' in \emph{\JournalTitle{Proc. Adv. Neural Inf. Process. Syst.}}, 2022, pp. 16\,624--16\,636.

\bibitem{lee2025hierspeechpp}
S.-H. Lee, H.-Y. Choi, S.-B. Kim, and S.-W. Lee, ``{HierSpeech++}: Bridging the gap between semantic and acoustic representation of speech by hierarchical variational inference for zero-shot speech synthesis,'' \emph{\JournalTitle{IEEE Trans. Neural Netw. Learn. Syst.}}, vol.~36, no.~10, 2025, pp. 18\,422--18\,436.

\bibitem{qian2020}
K.~Qian, Y.~Zhang, S.~Chang, M.~Hasegawa-Johnson, and D.~Cox, ``Unsupervised speech decomposition via triple information bottleneck,'' in \emph{\JournalTitle{Proc. Int. Conf. Mach. Learn.}}, 2020, pp. 7836--7846.

\bibitem{choi2023diffhiervc}
H.-Y. Choi, S.-H. Lee, and S.-W. Lee, ``{Diff-HierVC}: Diffusion-based hierarchical voice conversion with robust pitch generation and masked prior for zero-shot speaker adaptation,'' in \emph{\JournalTitle{Proc. INTERSPEECH}}, 2023, pp. 2283--2287.

\bibitem{choi2024dddmvc}
H.-Y. Choi, S.-H. Lee, and S.-W. Lee, ``{DDDM-VC}: Decoupled denoising diffusion models with disentangled representation and prior mixup for verified robust voice conversion,'' in \emph{\JournalTitle{Proc. Ann. AAAI Conf. Artif. Intell.}}, 2024, pp. 17\,862--17\,870.

\bibitem{kittler1998}
J.~Kittler, M.~Hatef, R.~P.~W. Duin, and J.~Matas, ``On combining classifiers,'' \emph{\JournalTitle{IEEE Trans. Pattern Anal. Mach. Intell.}}, vol.~20, no.~3, 1998, pp. 226--239.

\bibitem{loshchilov2019}
I.~Loshchilov and F.~Hutter, ``Decoupled weight decay regularization,'' in \emph{\JournalTitle{Proc. Int. Conf. Learn. Represent.}}, 2019, pp. 1--19.

\bibitem{loshchilov2017}
I.~Loshchilov and F.~Hutter, ``{SGDR}: Stochastic gradient descent with warm restarts,'' in \emph{\JournalTitle{Proc. Int. Conf. Learn. Represent.}}, 2017, pp. 1--16.

\bibitem{healy2024uniform}
J.~Healy and L.~McInnes, ``Uniform manifold approximation and projection,'' \emph{\JournalTitle{Nat. Rev. Methods Primers}}, vol.~4, 2024, p.~82.

\bibitem{uriguen2015}
J.~A. Urig{\"u}en and B.~Garcia-Zapirain, ``{EEG} artifact removal---state-of-the-art and guidelines,'' \emph{\JournalTitle{J. Neural Eng.}}, vol.~12, no.~3, 2015, p. 031001.

\bibitem{guo2017}
C.~Guo, G.~Pleiss, Y.~Sun, and K.~Q. Weinberger, ``On calibration of modern neural networks,'' in \emph{\JournalTitle{Proc. Int. Conf. Mach. Learn.}}, 2017, pp. 1321--1330.

\end{thebibliography}

\end{document}